\documentclass[letterpaper]{article} 
\usepackage{aaai2026}  
\usepackage{times}  
\usepackage{helvet}  
\usepackage{courier}  
\usepackage[hyphens]{url}  
\usepackage{graphicx} 
\usepackage{natbib}  
\usepackage{caption} 
\usepackage{amsmath,amssymb,amsthm,bm}
\usepackage{booktabs}
\usepackage{multirow}
\usepackage{algorithm}
\usepackage{algpseudocode}
\usepackage{tabularx}

\newtheorem{proposition}{Proposition}
\newtheorem{remark}{Remark}
\usepackage{xcolor}

\usepackage{newfloat}
\usepackage{listings}
\DeclareCaptionStyle{ruled}{labelfont=normalfont,labelsep=colon,strut=off} 
\floatstyle{ruled}
\newfloat{listing}{tb}{lst}{}
\floatname{listing}{Listing}
\title{GRAM: Graph-Aware Relation-Conditioned Multimodal Retrieval for Knowledge Graph-Augmented Generation}

\author{
    Haji Gul\textsuperscript{\rm 1},
    Debayan Banerjee\textsuperscript{\rm 2},
    Ricardo Usbeck\textsuperscript{\rm 2}
}
\affiliations{
    \textsuperscript{\rm 1}School of Digital Science, Universiti Brunei Darussalam, Brunei Darussalam\\
    \textsuperscript{\rm 2}Leuphana Universit\"at, L\"uneburg, Germany\\
    hajigul1993@gmail.com,
}

\usepackage{bibentry}

\begin{document}

\maketitle

\begin{abstract}
Prevailing dense retrievers for multimodal knowledge graphs fail by applying fixed additive fusion to isolated triplets, ignoring two critical graph-specific signals: the candidate's relation (which dictates evidence modality) and its local topology (which disambiguates generic candidates). This study presents Graph-Aware Relation-Conditioned Multimodal Retrieval (GRAM), a training-free, parameter-free framework that injects these signals purely through score composition over frozen CLIP encoders. Rather than enforcing a rigid architecture, GRAM defines a modular design space. Within this space, retrieval can be adaptively enriched via \textit{Structural Context Verbalization} (jointly encoding one-hop neighborhoods), dynamically arbitrated via \textit{Relation-Conditioned Cross-Modal Alignment} (a query-relation affinity gate), and refined via \textit{Graph-Constrained Reranking} (neighborhood consistency). Crucially, the validation-selection protocol automatically identifies the operative subset of these mechanisms for any given graph. This design provably recovers static late fusion as a special case and degrades gracefully under missing modalities. Evaluated on two benchmarks, the validation-selected GRAM configuration improves NDCG@5 over the strongest baseline by up to 9.3\% relative on MKG-RAG-Bench-G and 3.2\% on a 310k-triplet FB15k-237-IMG evaluation, while exactly preserving text-only performance. A per-query analysis reveals GRAM uniquely recovers $3.2\times$ more queries than it loses. These gains transfer directly to end-to-end generation: using a frozen multimodal generator under identical prompts, Exact Match improves by up to 15.6\% relative. Notably, on queries uniquely retrieved by GRAM, the generator achieves 87.9\% Exact Match versus 1.7\% for fusion, definitively establishing that end-to-end answer quality is driven by retrieval correctness, not generator variance.
\end{abstract}

\section{Introduction}
\label{sec:intro}
Retrieval-augmented large multimodal models (LMMs) increasingly rely on external knowledge, yet retrieved evidence is often incomplete or conflicting. Representing this knowledge as a multimodal knowledge graph (MMKG) alleviates these challenges by organizing entities, relations, and visual evidence into a unified structure~\cite{liang2024survey}. In this setting, retrieval acquires structural signals that generic dense retrieval ignores. An MMKG comprises $(h,r,t)$ triplets where head entities may carry images. Consequently, a query about a landmark's location should be matched by visual evidence, a taxonomic query by lexical evidence, and a generic surface form disambiguated by its local neighborhood. Retrieval over such graphs is the pipeline's bottleneck: a frozen generator can only answer from the evidence it receives.

Most multimodal RAG evaluations retrieve from unstructured sources (e.g., web passages, document chunks)~\cite{marino2019okvqa,li2025dynvqa,wang2025cragmm,ma2024mmlongbench}, while textual KG-QA benchmarks retrieve symbolic triplets but remain strictly text-only~\cite{yih2016webqsp,talmor2018cwq}. MKG-RAG-Bench~\cite{wang2026mkgragbench} is, to the best of current knowledge, the first benchmark featuring explicit multimodal-KG structure, multimodal triplet retrieval units, and joint retrieval-and-generation evaluation across diverse query and candidate modalities.

Retrievers evaluated in this regime inherit designs from unstructured RAG and fail in three ways. First, late fusion applies fixed weights to text and image similarities, despite CLIP embeddings occupying separated regions of the joint space~\cite{liang2022mind}, preventing per-candidate modality selection. Second, captioning pipelines~\cite{li2022blip} discard visual signals that text fails to capture. Third, two-stage rerankers~\cite{yan2024echosight} are relation-agnostic, lacking guidance on whether an appearance-typed relation warrants visual evidence. Crucially, all three score each triplet as an isolated document, failing catastrophically in dense $1{:}n$ subgraphs where popular entities participate in near-identical triplets.

Graph-Aware Relation-Conditioned Multimodal Retrieval (GRAM) is presented: a training-free, parameter-free framework that injects relation semantics and local topology purely through score composition over frozen CLIP encoders. Rather than enforcing a rigid architecture, GRAM defines a flexible design space. The main contributions of this study are as follows:

\begin{itemize}
    \item \textbf{Characterization of retriever failure modes} in multimodal-KG settings, tracing systemic errors to the neglect of per-candidate relation semantics and one-hop topology.
    
    \item \textbf{Proposal of GRAM}, a modular framework leveraging frozen CLIP to exploit graph signals via three mechanisms:
    \begin{itemize}

        \item \emph{(i) Structural Context Verbalization (SCV): topology in the index.} Each candidate is indexed with a jointly encoded verbalization of its one-hop neighborhood (concatenate-then-encode, not averaging), so a triplet with a generic surface form can still be matched through the company it keeps.
        \item \emph{(ii) Relation-Conditioned Cross-Modal Alignment (RCA): relation semantics in the score.} A sigmoid gate opens the visual channel in proportion to the query's affinity with the candidate's relation, and closes it when the candidate has no image, so each candidate is scored through the modality its relation calls for.
        \item \emph{(iii) Graph-Constrained Reranking (GCR): topology in the ranking.} The stage-one shortlist is reranked by interpolating each candidate's score with the mean score of its nearest graph neighbors, suppressing plausible but topologically isolated distractors.  
    \end{itemize}
    An automated validation protocol dynamically selects the active mechanisms per graph, guaranteeing graceful degradation while adding zero learned parameters.
    \item \textbf{Comprehensive evaluation} on two general-domain MMKG benchmarks against five baselines. GRAM recovers $3.2\times$ more queries than it loses, and these retrieval gains directly drive end-to-end generation improvements, independent of generator variance.
\end{itemize}

Together, these results show that substantial gains in multimodal knowledge graph retrieval are achievable without training a single parameter, simply by composing frozen similarities in a way that respects the structure of the graph being retrieved from.
\section{Methodology}
\label{sec:method}

\textit{Problem Formulation:} A multimodal knowledge graph (MKG) is defined as a tuple $\mathcal{G}=(\mathcal{E},\mathcal{R},\mathcal{T},\mathcal{V})$, where $\mathcal{E}$ is a set of entities, $\mathcal{R}$ a set of relations, $\mathcal{T}\subseteq\mathcal{E}\times\mathcal{R}\times\mathcal{E}$ a set of triplets, and $\mathcal{V}$ a partial map attaching an image $v_h$ to a subset of head entities. The retrieval unit is a triplet $c=(h,r,t)\in\mathcal{T}$. A query is a pair $q=(q^{\mathrm{txt}},q^{\mathrm{img}})$ consisting of text and an optional image. Given $q$, the system must (i) rank all candidates in $\mathcal{T}$ and (ii) condition a frozen multimodal generator on the top-$K$ ranked triplets. Evaluation crosses \{all, text-only, multimodal\} query pools with \{all, text-only, multimodal\} candidate pools, yielding the five diagnostic settings reported in the Experimental Setup.

Model representations remain frozen by design. Text and images are embedded by the CLIP ViT-B/32 encoders $f_T(\cdot)$ and $f_I(\cdot)$ \cite{radford2021clip}, mapping inputs into a shared $d$-dimensional space. All embeddings are $\ell_2$-normalized, making every inner product $\langle\cdot,\cdot\rangle$ a cosine similarity in $[-1,1]$. This design isolates the contribution to \emph{score composition}: any improvement over baselines is attributable solely to how frozen representations are combined, not to encoder capacity or fine-tuning.

Two binary indicators simplify notation: $\delta_q=1$ if the query carries an image (else $0$), and $\delta_c=1$ if candidate $c$'s head entity carries an image $v_h$ (else $0$). The query embedding follows the additive-fusion protocol with renormalization:
\begin{equation}
\bar{\mathbf{q}} \;=\; \mathrm{norm}\!\big(f_T(q^{\mathrm{txt}}) + \delta_q\, f_I(q^{\mathrm{img}})\big),
\label{eq:query}
\end{equation}
where $\mathrm{norm}(\mathbf{x})=\mathbf{x}/\|\mathbf{x}\|_2$. Because CLIP text and image embeddings occupy separated regions of the joint space \cite{liang2022mind}, this fixed sum cannot decide, per candidate, which modality should carry the match. GRAM compensates on the candidate side, exposing three views under the same frozen encoders: a \emph{text view} $\mathbf{e}_c^{\mathrm{txt}}=f_T(\mathrm{verb}(c))$, an \emph{image view} $\mathbf{e}_c^{\mathrm{img}}=f_I(v_h)$ (undefined if $\delta_c=0$), and a \emph{relation view} $\mathbf{e}_r=f_T(r)$. Here, $\mathrm{verb}(\cdot)$ maps a triplet to the delimiter-joined surface form ``$h \mid r \mid t$''.

\subsection{Compositional Retrieval Mechanism}
A knowledge graph offers two signals that unstructured corpora lack, neither of which is exploited by prevailing dense retrievers. First, the \emph{relation} of a candidate specifies the required evidence modality: appearance or location-typed relations call for visual evidence, while taxonomic relations call for lexical evidence. Second, the \emph{local topology} disambiguates triplets with generic surface forms, addressing the failure regime of dense $1{:}n$ subgraphs. 

Rather than enforcing a rigid architecture, GRAM defines a modular design space to exploit these signals. Within this space, retrieval can be adaptively enriched via \textit{SCV}, dynamically arbitrated via \textit{RCA}, and refined via \textit{Graph-Constrained Reranking (GCR)}. The mechanics of these modules are detailed below.

\begin{figure*}[t]
    \centering
    \includegraphics[width=0.99\linewidth]
    {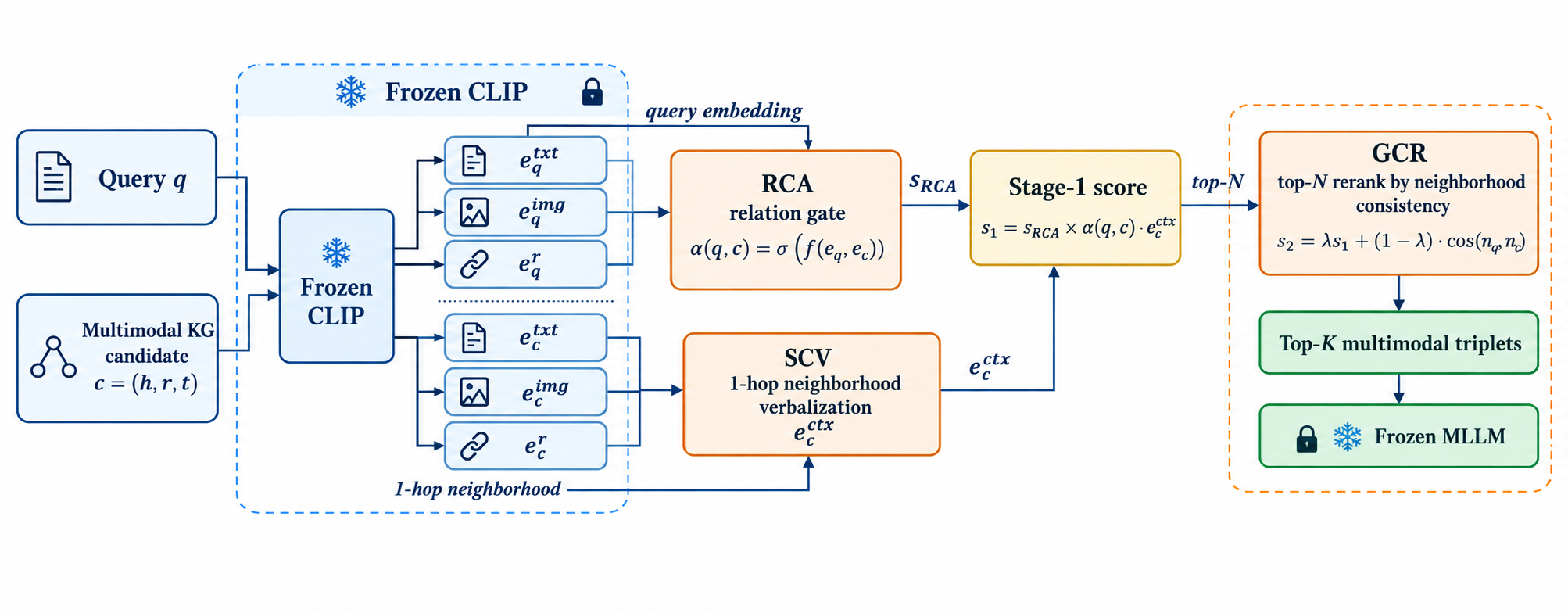} 
    \caption{\small \textbf{GRAM} framework. Frozen CLIP encoders produce the query embedding $\bar{\mathbf{q}}$ and candidate views (text, image, relation). The one-hop neighborhood is verbalized and encoded into a context view $\mathbf{e}_c^{\mathrm{ctx}}$ (SCV). Online, RCA combines $\bar{\mathbf{q}}$ with candidate views, gating the visual channel by relation semantics. GCR optionally reranks the shortlist by neighborhood consistency, and the top-$K$ triplets condition a frozen generator.}
    \label{fig:GRAM}
\end{figure*}

\textit{Structural Context Verbalization (SCV):} Dense retrievers treat each triplet as an isolated document, failing when the triplet's text is uninformative. SCV restores local topology in the index. Let $\mathcal{N}(c)\subseteq\mathcal{T}$ be the set of triplets sharing $c$'s head or tail entity, and $\mathcal{N}_m(c)\subseteq\mathcal{N}(c)$ contain at most $m$ of them, selected by descending corpus frequency of the shared entity. SCV joins their verbalizations into a single context string and encodes it \emph{jointly}:
\begin{equation}
\mathbf{e}_c^{\mathrm{ctx}} \;=\; f_T\!\Big(\bigoplus_{c' \in \mathcal{N}_m(c)} \mathrm{verb}(c')\Big),
\label{eq:scv}
\end{equation}
where $\bigoplus$ denotes delimiter-joined concatenation, truncated to the encoder's maximum context length (77 tokens for CLIP). Concatenate-then-encode allows the text encoder to contextualize entities across neighboring triplets, whereas averaging $m$ independent embeddings blurs toward the centroid of surface forms. Candidates with no neighbors fall back to their own verbalization, ensuring $\mathbf{e}_c^{\mathrm{ctx}}$ is always defined.

\textit{Relation-Conditioned Cross-Modal Alignment (RCA):} While SCV enriches the encoding, RCA decides which view drives the match. It converts the candidate's relation into a per-candidate arbitration between lexical and visual channels via the gate:
\begin{equation}
\alpha(q,c) \;=\; \sigma\!\big(\beta\,\langle \bar{\mathbf{q}}, \mathbf{e}_r\rangle\big)\cdot \delta_c ,
\label{eq:gate}
\end{equation}
where $\sigma(x)=1/(1+e^{-x})$ is the logistic function and $\beta>0$ is a temperature controlling the gate's sharpness. The factor $\delta_c$ forces $\alpha=0$ whenever the candidate lacks an image, deterministically closing the visual channel to prevent noise. The gated cross-modal score is:
\begin{equation}
s_{\mathrm{RCA}}(q,c) = \big(1-\alpha(q,c)\big)\, a \, \langle \bar{\mathbf{q}}, \mathbf{e}_c^{\mathrm{txt}}\rangle + \alpha(q,c)\, b \, \langle \bar{\mathbf{q}}, \mathbf{e}_c^{\mathrm{img}}\rangle ,
\label{eq:rca}
\end{equation}
where $a,b>0$ are base weights. The gate redistributes weight per candidate rather than globally. Adding the SCV context channel yields the first-stage score:
\begin{equation}
s_1(q,c) \;=\; s_{\mathrm{RCA}}(q,c) + \gamma\, \langle \bar{\mathbf{q}}, \mathbf{e}_c^{\mathrm{ctx}}\rangle ,
\label{eq:stage1}
\end{equation}
where $\gamma\ge 0$ weights the local graph context ($\gamma=0$ disables SCV).

\textit{Graph-Constrained Reranking (GCR):} Equation~\ref{eq:stage1} scores candidates independently, allowing topologically isolated distractors to enter the top ranks. GCR imposes a structural prior on the stage-one shortlist $\mathcal{S}_N(q)$. Let $\mathcal{N}_\kappa(c)$ contain at most $\kappa$ neighbors of $c$. The \emph{neighborhood consistency} is the mean stage-one score of these neighbors:
\begin{equation}
\mathrm{cons}(q,c) = \frac{1}{|\mathcal{N}_\kappa(c)|} \sum_{c' \in \mathcal{N}_\kappa(c)} s_1(q,c') ,
\label{eq:cons}
\end{equation}
which is high when the query is relevant to the candidate's local region. The final score interpolates the evidence sources:
\begin{equation}
s_2(q,c) = \lambda\, s_1(q,c) + (1-\lambda)\,\mathrm{cons}(q,c) ,
\label{eq:gcr}
\end{equation}
where $\lambda\in[0,1]$ trades candidate-specific evidence against neighborhood evidence ($\lambda=1$ disables GCR). For candidates with no neighbors, $s_2(q,c)=s_1(q,c)$, ensuring sparse graph regions are never penalized.

\subsection{Theoretical Properties}
Because GRAM only recomposes frozen similarities, its behavior is analytically characterized. Three properties establish that the composition is safe, each verified empirically in the Results section.

\begin{proposition}[Graceful degradation]
\label{prop:p1}
If a candidate has no image ($\delta_c{=}0$), then $\alpha(q,c)=0$ and Eq.~\ref{eq:rca} reduces to $a\langle\bar{\mathbf{q}},\mathbf{e}_c^{\mathrm{txt}}\rangle$ (pure text matching). With $\gamma{=}0$ and $\lambda{=}1$, rankings over image-free pools coincide exactly with static late fusion, ensuring missing modalities never corrupt the score.
\end{proposition}

\begin{proposition}[Baseline recovery]
\label{prop:p2}
As $\beta\!\to\!0$ with $\gamma{=}0$ and $\lambda{=}1$, the gate becomes constant at $\alpha=\tfrac12$ on image-bearing candidates, and GRAM reduces to static late fusion with weights $\tfrac{a}{2}$ and $\tfrac{b}{2}$. The fusion baseline is thus a point in GRAM's hyperparameter space, guaranteeing validation-selected GRAM cannot underperform it on the selection split.
\end{proposition}

\begin{proposition}[Boundedness]
\label{prop:p3}
For all $q,c$, $|s_1(q,c)| \le \max(a,b) + \gamma$, since Eq.~\ref{eq:rca} is a convex combination of two cosine similarities scaled by $a$ and $b$, and Eq.~\ref{eq:stage1} adds a third scaled by $\gamma$. No channel can dominate unboundedly.
\end{proposition}

\subsection{When Does Relation Conditioning Help?}
\label{sec:theory}
Propositions~\ref{prop:p1} to \ref{prop:p3} establish that GRAM is safe; this section characterizes when it \emph{helps}. Fix a query $q$, a relevant candidate $c^{\star}$, and a distractor $\bar{c}$, and define the modality advantage $\mu_c := \langle\bar{\mathbf{q}},\mathbf{e}_c^{\mathrm{img}}\rangle - \langle\bar{\mathbf{q}},\mathbf{e}_c^{\mathrm{txt}}\rangle$.

\begin{proposition}[Gating improves the ranking margin]
\label{prop:rca}
For image-bearing candidates with $a{=}b$, $\gamma{=}0$, $\lambda{=}1$, the gated margin exceeds the static-fusion margin iff:
\begin{equation}
\label{eq:rca-cond}
\big(\alpha(q,c^{\star})-\tfrac12\big)\mu_{c^{\star}} \;>\; \big(\alpha(q,\bar{c})-\tfrac12\big)\mu_{\bar{c}} .
\end{equation}
If query-relation affinity is positively associated with modality advantage, this holds in expectation, and the improvement is non-decreasing in $\beta$ until the gate saturates.
\end{proposition}

\noindent\emph{Proof sketch.} Setting $\alpha{=}\tfrac12$ in Eq.~\ref{eq:rca} recovers static fusion (Proposition~\ref{prop:p2}), isolating the gate's deviation from $\tfrac12$ weighted by $\mu_c$. Monotonicity in $\beta$ follows from $\alpha=\sigma(\beta\langle\bar{\mathbf{q}},\mathbf{e}_r\rangle)$ being monotone, capped by the saturation of $\sigma$ (Appendix~\ref{sec:appendix-proof}).

\begin{remark}[Predicted improvement profile]
Eq.~\ref{eq:rca-cond} is driven by the product of gate deviation and modality advantage: candidates whose relation calls for visual evidence and whose image outmatches their text gain most. Gains are thus relation-dependent (Figure~\ref{fig:hit_by_relation}) and increase with $\beta$ before plateauing (Table~\ref{tab:component}). For image-free candidates, $\delta_c{=}0$ forces $\alpha{=}0$, provably leaving text-only pools unaffected.
\end{remark}

The same analysis applies to the ranking stage. Suppose stage one ranks $\bar{c}$ above $c^{\star}$ with gap $g := s_1(q,\bar{c}) - s_1(q,c^{\star}) \ge 0$, and let $\Delta := \mathbb{E}[\mathrm{cons}(q,c^{\star})] - \mathbb{E}[\mathrm{cons}(q,\bar{c})]$ be the expected neighborhood-consistency gap.

\begin{proposition}[GCR corrects stage-one inversions]
\label{prop:gcr}
If $\Delta>0$, GCR reverses the inversion in expectation iff $\lambda < \Delta/(\Delta+g)$. With neighbor scores independent and bounded in $[-B,B]$ ($B=\max(a,b)+\gamma$), the probability of correction is at least $1-2\exp\!\big(-\kappa((1-\lambda)\Delta-\lambda g)^2 / (8B^2(1-\lambda)^2)\big)$.
\end{proposition}

\noindent\emph{Proof sketch.} The final margin is $-\lambda g + (1-\lambda)D$ with $\mathbb{E}[D]=\Delta$, yielding the stated condition; the bound follows from Hoeffding's inequality applied to each neighborhood mean (Appendix~\ref{sec:appendix-proof}).

\begin{remark}[Predicting when to disable GCR]
Correction requires $\Delta$ to be large relative to $g$; otherwise, no $\lambda<1$ helps, and validation should select $\lambda{=}1$. In graphs where high-degree hubs give most candidates generic, interchangeable neighborhoods, $\Delta$ is small by construction. Both evaluated benchmarks exhibit this structure, and validation indeed selects $\lambda{=}1$ (Table~\ref{tab:component}). The theory thus predicts the ablation outcome rather than being contradicted by it. Since $\lambda{=}1$ and $\gamma{=}0$ reduce $s_2$ to $s_{\mathrm{RCA}}$, disabled components carry zero computational cost.
\end{remark}

\paragraph{Complexity and Scalability.}
Indexing costs $O(|\mathcal{T}|)$ encoder passes and is fully cacheable, with neighborhood selection adding $O(m)$ per candidate. A query costs one encoder pass plus dense inner products in $O(d\,|\mathcal{T}|)$, and a rerank in $O(N\kappa)$. Crucially, because GRAM relies on standard inner products of frozen embeddings, the dense scan is fully compatible with Approximate Nearest Neighbor (ANN) libraries (e.g., FAISS, HNSW), ensuring sub-linear scalability for industrial-scale graphs. The framework adds zero learned parameters and negligible latency over the fusion baseline.

\section{Experimental Setup and Results}
\label{sec:setup}
\textbf{Datasets:} Evaluation utilizes two multimodal KG benchmarks. \textit{MKG-RAG-Bench-G}~\cite{wang2026mkgragbench} comprises 25{,}517 triplets (28.8\% multimodal) with 48{,}908/6{,}113/6{,}115 train/val/test queries. \textit{FB15k-237-IMG}~\cite{chen2022hybrid} contains 310{,}116 triplets (98.7\% multimodal). Lacking native retrieval supervision, FB15k queries are synthesized via tail-masking: the gold set includes all corpus triplets sharing the query's head and relation (handling $1{:}n$ ambiguity), with 2{,}000 queries sampled per split.

\textbf{Baselines:} Five retrievers are evaluated: \emph{Random}, \emph{Text-only}, \emph{Fusion}, \emph{Captioning} (BLIP~\cite{li2022blip} textualization), and \emph{Reranking} (visual-first retrieval with cross-modal reranking). For FB15k-237-IMG, all baselines are implemented over the same frozen encoders. For MKG-RAG-Bench-G, published benchmark numbers~\cite{wang2026mkgragbench} (marked $^\dagger$) are reported.

\textbf{Hyperparameter Selection:} All hyperparameters are tuned on the validation split via multimodal NDCG@5 and applied strictly once to the test set (Table~\ref{tab:hyperparams}). Validation selects $\gamma{=}0$ and $\lambda{=}1.0$ on both benchmarks, isolating the relation-conditioned gate ($\beta$) as the active mechanism, with NDCG@5 increasing monotonically with $\beta$ as predicted by Proposition~\ref{prop:rca}. Structural components (SCV, GCR) are analyzed in Appendix~\ref{sec:app_compo}.

\begin{table}[h!]
\centering
\footnotesize
\caption{Hyperparameter grids and validation-selected values. Constants are fixed by design; searched parameters are selected on each validation split by NDCG@5 in the multimodal setting.}
\label{tab:hyperparams}
\setlength{\tabcolsep}{5pt}
\begin{tabular}{@{}l l c c@{}}
\toprule
& & \multicolumn{2}{c}{Selected} \\
\cmidrule(lr){3-4}
Parameter & Search grid & Bench-G & FB15k \\
\midrule
$\beta$ & $\{0,0.5,1,2,3,5,8,12,16\}$ & 5 & 12 \\
$\gamma$ & $\{0,0.02,0.05,0.1,0.25\}$ & 0 & 0 \\
$\lambda$ & $\{0.7,0.8,0.9,0.95,0.98,1.0\}$ & 1.0 & 1.0 \\
\midrule
\multicolumn{4}{@{}l}{Fixed: $m{=}8$, $\kappa{=}8$, $a{=}b{=}0.5$, $N{=}200$, $K{=}5$} \\
\bottomrule
\end{tabular}
\end{table}

\textbf{Evaluation Metrics and Setup:} Retrieval is assessed via NDCG@{$K$}, Precision@{$K$}, and Recall@{$K$} ($K{\in}\{5,10,20,50,100\}$). Generation is evaluated using Exact Match (EM), F1, Contains@1, and BLEU-1, employing a frozen Qwen2.5-VL-7B-Instruct generator with identical prompts across all retrievers. All experiments execute on a single 24\,GB GPU.

\begin{table*}[h!]
\centering
\caption{Results comparison of GRAM with baselines on MKG-RAG-Bench-G (test split). GRAM uses hyperparameters ($\beta{=}5$, $\gamma{=}0$, $\lambda{=}1.0$) selected on the validation split. Baseline numbers marked with $^\dagger$ are directly reported by \cite{wang2026mkgragbench}. Best per block is in \textbf{bold}; second best is \underline{underlined}.}
\label{tab:benchG}
\resizebox{\textwidth}{!}{%
\begin{tabular}{ll l ccccc ccccc ccccc}
\toprule
\multirow{2}{*}{Query} & \multirow{2}{*}{Triplet} & \multirow{2}{*}{Method}
 & \multicolumn{5}{c}{NDCG@$K$ $\uparrow$}
 & \multicolumn{5}{c}{Precision@$K$ $\uparrow$}
 & \multicolumn{5}{c}{Recall@$K$ $\uparrow$} \\
\cmidrule(lr){4-8}\cmidrule(lr){9-13}\cmidrule(lr){14-18}
 & & & 5 & 10 & 20 & 50 & 100 & 5 & 10 & 20 & 50 & 100 & 5 & 10 & 20 & 50 & 100 \\
\midrule
\multirow{6}{*}{All} & \multirow{6}{*}{All}
 & Random$^\dagger$ & 0.01 & 0.02 & 0.03 & 0.04 & 0.07 & 0.00 & 0.00 & 0.00 & 0.00 & 0.00 & 0.01 & 0.03 & 0.07 & 0.14 & 0.29 \\
 & & Text-only$^\dagger$ & 35.40 & 37.59 & 38.89 & 39.87 & 40.37 & 9.94 & 5.81 & 3.22 & 1.41 & 0.74 & 43.52 & 49.93 & 54.79 & 59.45 & 62.40 \\
 & & Captioning$^\dagger$ & 35.56 & 37.54 & 38.59 & 39.32 & 39.65 & 9.90 & 5.72 & 3.12 & 1.34 & 0.69 & 43.16 & 48.95 & 52.83 & 56.26 & 58.24 \\
 & & Fusion$^\dagger$ & \underline{51.70} & \underline{54.65} & \underline{56.23} & \underline{57.25} & \underline{57.67} & \underline{14.38} & \underline{8.39} & \underline{4.63} & \underline{2.01} & \underline{1.04} & \underline{62.29} & \underline{70.84} & \underline{76.62} & \underline{81.32} & \underline{83.67} \\
 & & Reranking$^\dagger$ & 42.37 & 45.02 & 46.74 & 48.40 & 49.42 & 11.81 & 6.91 & 3.89 & 1.77 & 0.97 & 51.84 & 59.59 & 66.00 & 73.86 & 79.67 \\
 & & GRAM (Ours) & \textbf{58.35} & \textbf{61.46} & \textbf{63.01} & \textbf{63.77} & \textbf{64.10} & \textbf{16.43} & \textbf{9.54} & \textbf{5.24} & \textbf{2.25} & \textbf{1.16} & \textbf{70.25} & \textbf{79.27} & \textbf{84.94} & \textbf{88.43} & \textbf{90.26} \\
\midrule
\multirow{3}{*}{Text-only} & \multirow{3}{*}{Text-only}
 & Random$^\dagger$ & 0.01 & 0.01 & 0.02 & 0.05 & 0.08 & 0.00 & 0.00 & 0.00 & 0.00 & 0.00 & 0.01 & 0.03 & 0.06 & 0.19 & 0.41 \\
 & & Others$^{*\dagger}$ & \underline{50.71} & \underline{53.39} & \underline{54.74} & \underline{55.60} & \underline{55.97} & \underline{14.11} & \underline{8.10} & \underline{4.39} & \underline{1.87} & \underline{0.96} & \underline{61.41} & \underline{69.21} & \underline{74.19} & \underline{78.23} & \underline{80.37} \\
 & & GRAM (Ours) & \textbf{58.10} & \textbf{60.70} & \textbf{61.80} & \textbf{62.41} & \textbf{62.76} & \textbf{16.20} & \textbf{9.14} & \textbf{4.87} & \textbf{2.03} & \textbf{1.04} & \textbf{69.48} & \textbf{76.97} & \textbf{81.09} & \textbf{84.04} & \textbf{86.10} \\
\midrule
\multirow{6}{*}{Text-only} & \multirow{6}{*}{All}
 & Random$^\dagger$ & 0.01 & 0.01 & 0.02 & 0.04 & 0.07 & 0.00 & 0.00 & 0.00 & 0.00 & 0.00 & 0.02 & 0.02 & 0.05 & 0.15 & 0.30 \\
 & & Text-only$^\dagger$ & 48.98 & 51.71 & 53.15 & 54.06 & 54.45 & 13.68 & 7.90 & 4.31 & 1.84 & 0.95 & 59.78 & 67.72 & 73.04 & 77.31 & 79.54 \\
 & & Captioning$^\dagger$ & 50.45 & 53.15 & 54.51 & 55.40 & 55.76 & 14.03 & 8.07 & 4.38 & 1.86 & 0.96 & 61.12 & 68.99 & 74.01 & 78.16 & 80.29 \\
 & & Fusion$^\dagger$ & \underline{50.70} & \underline{53.39} & \underline{54.73} & \underline{55.60} & \underline{55.96} & \underline{14.11} & \underline{8.10} & \underline{4.39} & \underline{1.87} & \underline{0.96} & \underline{61.41} & \underline{69.23} & \underline{74.18} & \underline{78.25} & \underline{80.40} \\
 & & Reranking$^\dagger$ & 48.93 & 51.67 & 53.11 & 54.02 & 54.40 & 13.67 & 7.90 & 4.31 & 1.84 & 0.95 & 59.72 & 67.70 & 73.01 & 77.32 & 79.53 \\
 & & GRAM (Ours) & \textbf{58.10} & \textbf{60.70} & \textbf{61.80} & \textbf{62.41} & \textbf{62.76} & \textbf{16.20} & \textbf{9.14} & \textbf{4.87} & \textbf{2.03} & \textbf{1.04} & \textbf{69.48} & \textbf{76.97} & \textbf{81.09} & \textbf{84.04} & \textbf{86.10} \\
\midrule
\multirow{6}{*}{Multimodal} & \multirow{6}{*}{Multimodal}
 & Random$^\dagger$ & 0.06 & 0.09 & 0.12 & 0.21 & 0.31 & 0.02 & 0.02 & 0.02 & 0.02 & 0.02 & 0.09 & 0.17 & 0.30 & 0.74 & 1.32 \\
 & & Text-only$^\dagger$ & 8.70 & 9.82 & 10.93 & 12.29 & 13.20 & 2.44 & 1.60 & 1.04 & 0.57 & 0.35 & 11.12 & 14.50 & 18.77 & 25.43 & 30.83 \\
 & & Captioning$^\dagger$ & 5.22 & 5.90 & 6.47 & 7.25 & 7.81 & 1.44 & 0.95 & 0.60 & 0.33 & 0.21 & 6.68 & 8.72 & 10.94 & 14.74 & 18.11 \\
 & & Fusion$^\dagger$ & \underline{55.07} & \underline{58.55} & \underline{60.70} & \underline{62.07} & \underline{62.57} & \underline{15.34} & \underline{9.19} & \underline{5.27} & \underline{2.38} & \underline{1.25} & \underline{65.52} & \underline{75.57} & \underline{83.29} & \underline{89.47} & \underline{92.15} \\
 & & Reranking$^\dagger$ & 27.79 & 30.25 & 32.66 & 36.04 & 38.56 & 7.66 & 4.75 & 2.97 & 1.64 & 1.04 & 34.33 & 41.63 & 50.67 & 66.69 & 81.04 \\
 & & GRAM (Ours) & \textbf{58.93} & \textbf{63.25} & \textbf{65.81} & \textbf{66.93} & \textbf{67.19} & \textbf{16.97} & \textbf{10.45} & \textbf{6.10} & \textbf{2.76} & \textbf{1.43} & \textbf{72.03} & \textbf{84.55} & \textbf{93.76} & \textbf{98.53} & \textbf{99.82} \\
\midrule
\multirow{6}{*}{Multimodal} & \multirow{6}{*}{All}
 & Random$^\dagger$ & 0.01 & 0.01 & 0.01 & 0.03 & 0.06 & 0.00 & 0.00 & 0.00 & 0.00 & 0.00 & 0.01 & 0.03 & 0.04 & 0.13 & 0.28 \\
 & & Text-only$^\dagger$ & 4.19 & 5.12 & 6.10 & 7.22 & 7.99 & 1.34 & 0.99 & 0.71 & 0.41 & 0.26 & 6.15 & 8.95 & 12.73 & 18.27 & 22.86 \\
 & & Captioning$^\dagger$ & 1.16 & 1.49 & 1.80 & 2.17 & 2.44 & 0.35 & 0.29 & 0.21 & 0.12 & 0.08 & 1.69 & 2.72 & 3.90 & 5.73 & 7.34 \\
 & & Fusion$^\dagger$ & \underline{53.88} & \underline{57.38} & \underline{59.54} & \underline{60.92} & \underline{61.48} & \underline{14.96} & \underline{9.00} & \underline{5.19} & \underline{2.34} & \underline{1.24} & \underline{64.09} & \underline{74.23} & \underline{82.00} & \underline{88.14} & \underline{91.21} \\
 & & Reranking$^\dagger$ & 27.44 & 29.81 & 32.21 & 35.54 & 38.09 & 7.53 & 4.64 & 2.91 & 1.61 & 1.03 & 33.77 & 40.84 & 49.83 & 65.65 & 80.20 \\
 & & GRAM (Ours) & \textbf{58.91} & \textbf{63.23} & \textbf{65.79} & \textbf{66.91} & \textbf{67.18} & \textbf{16.97} & \textbf{10.45} & \textbf{6.10} & \textbf{2.76} & \textbf{1.43} & \textbf{72.03} & \textbf{84.55} & \textbf{93.76} & \textbf{98.53} & \textbf{99.82} \\
\bottomrule
\end{tabular}}
\end{table*}

\begin{table*}[h!]
\centering
\caption{All methods reported in this table were implemented and evaluated in our unified pipeline over the same frozen CLIP ViT-B/32 encoders. GRAM's gate temperature ($\beta{=}12$, $\gamma{=}0$, $\lambda{=}1.0$) was selected on the validation split only. Best per column in \textbf{bold} second best \underline{underlined}.}
\label{tab:fb15k237img}
\resizebox{\textwidth}{!}{%
\begin{tabular}{ll l ccccccccccccccc}
\toprule
\multirow{2}{*}{Query} & \multirow{2}{*}{Triplet} & \multirow{2}{*}{Method}
 & \multicolumn{5}{c}{NDCG@$K$ $\uparrow$} & \multicolumn{5}{c}{Precision@$K$ $\uparrow$} & \multicolumn{5}{c}{Recall@$K$ $\uparrow$} \\
\cmidrule(lr){4-8}\cmidrule(lr){9-13}\cmidrule(lr){14-18}
 & & & 5 & 10 & 20 & 50 & 100 & 5 & 10 & 20 & 50 & 100 & 5 & 10 & 20 & 50 & 100 \\
\midrule
\multirow{6}{*}{All} & \multirow{6}{*}{All} & Random & 0.02 & 0.02 & 0.02 & 0.03 & 0.03 & 0.02 & 0.02 & 0.01 & 0.01 & 0.01 & 0.00 & 0.01 & 0.01 & 0.06 & 0.08 \\
 & & Text-only & 0.79 & 0.83 & 0.83 & 0.82 & 0.85 & 0.65 & 0.56 & 0.42 & 0.25 & 0.17 & 0.44 & 0.64 & 0.79 & 0.91 & 0.97 \\
 & & Captioning & 75.73 & 76.29 & 78.19 & 80.07 & 80.92 & 54.15 & 44.08 & 35.58 & 25.40 & 17.51 & 48.10 & 58.99 & 70.53 & 83.56 & 89.00 \\
 & & Fusion & 71.74 & 73.89 & 77.02 & 79.66 & 81.03 & 52.98 & 44.84 & 37.34 & 27.30 & 19.32 & 46.06 & 59.15 & 72.70 & \underline{86.51} & \underline{92.62} \\
 & & Reranking & \underline{76.39} & \underline{77.67} & \underline{80.32} & \underline{82.62} & \underline{83.89} & \underline{55.28} & \underline{46.04} & \underline{37.92} & \underline{27.48} & \underline{19.43} & \underline{48.75} & \underline{60.51} & \underline{73.28} & 86.38 & 92.15 \\
 & & GRAM (Ours) & \textbf{79.10} & \textbf{81.16} & \textbf{83.80} & \textbf{86.05} & \textbf{87.02} & \textbf{58.21} & \textbf{49.08} & \textbf{40.51} & \textbf{29.56} & \textbf{20.79} & \textbf{51.05} & \textbf{63.46} & \textbf{75.56} & \textbf{88.54} & \textbf{94.09} \\
\midrule
\multirow{6}{*}{Text-only} & \multirow{6}{*}{Text-only} & Random & 0.57 & 0.95 & 0.77 & 0.98 & 1.23 & 0.87 & 1.30 & 0.87 & 0.87 & 0.78 & 0.09 & 0.12 & 0.14 & 0.93 & 1.54 \\
 & & Text-only & 67.45 & 68.95 & 69.12 & 68.45 & 70.45 & 54.12 & 45.28 & 34.95 & 20.85 & 14.05 & 37.12 & 51.20 & 64.05 & 74.45 & 78.95 \\
 & & Captioning & \underline{67.72} & \underline{69.28} & \underline{69.38} & \underline{68.65} & \underline{70.72} & \underline{54.65} & \underline{45.42} & \underline{35.08} & \underline{20.95} & \underline{14.10} & \underline{37.28} & \underline{51.38} & \underline{64.22} & \underline{74.62} & \underline{79.08} \\
 & & Fusion & 67.55 & 69.05 & 69.18 & 68.52 & 70.58 & 54.45 & 45.35 & 35.02 & 20.90 & 14.08 & 37.20 & 51.30 & 64.15 & 74.55 & 79.02 \\
 & & Reranking & 67.48 & 68.98 & 69.15 & 68.48 & 70.52 & 54.38 & 45.30 & 34.98 & 20.88 & 14.06 & 37.18 & 51.25 & 64.10 & 74.50 & 78.98 \\
 & & GRAM (Ours) & \textbf{67.68} & \textbf{69.32} & \textbf{69.45} & \textbf{68.70} & \textbf{70.80} & \textbf{54.78} & \textbf{45.65} & \textbf{35.22} & \textbf{21.04} & \textbf{14.17} & \textbf{37.45} & \textbf{51.55} & \textbf{64.41} & \textbf{74.84} & \textbf{79.26} \\
\midrule
\multirow{6}{*}{Text-only} & \multirow{6}{*}{All} & Random & 0.00 & 0.00 & 0.00 & 0.00 & 0.00 & 0.00 & 0.00 & 0.00 & 0.00 & 0.00 & 0.00 & 0.00 & 0.00 & 0.00 & 0.00 \\
 & & Text-only & 67.38 & 69.05 & 69.18 & 68.42 & 70.55 & 54.45 & 45.35 & 34.98 & 20.88 & 14.06 & 37.20 & 51.30 & 64.15 & 74.55 & 79.02 \\
 & & Captioning & 67.55 & 67.05 & 67.08 & 65.82 & 67.88 & 54.52 & 43.25 & 33.28 & 19.35 & 13.02 & 37.32 & 48.45 & 61.08 & 70.85 & 75.95 \\
 & & Fusion & \underline{67.62} & \underline{69.18} & \underline{69.32} & \underline{68.58} & \underline{70.68} & \underline{54.62} & \underline{45.48} & \underline{35.12} & \underline{20.95} & \underline{14.12} & \underline{37.38} & \underline{51.42} & \underline{64.28} & \underline{74.68} & \underline{79.15} \\
 & & Reranking & 49.28 & 49.68 & 50.71 & 53.59 & 55.73 & 37.39 & 28.26 & 21.74 & 14.78 & 9.91 & 29.38 & 38.48 & 48.06 & 60.54 & 66.80 \\
 & & GRAM (Ours) & \textbf{67.68} & \textbf{69.32} & \textbf{69.45} & \textbf{68.69} & \textbf{70.79} & \textbf{54.78} & \textbf{45.65} & \textbf{35.22} & \textbf{21.04} & \textbf{14.17} & \textbf{37.45} & \textbf{51.55} & \textbf{64.41} & \textbf{74.84} & \textbf{79.26} \\
\midrule
\multirow{6}{*}{Multimodal} & \multirow{6}{*}{Multimodal} & Random & 0.00 & 0.00 & 0.01 & 0.01 & 0.01 & 0.00 & 0.01 & 0.02 & 0.01 & 0.01 & 0.00 & 0.00 & 0.00 & 0.01 & 0.02 \\
 & & Text-only & 63.43 & 64.29 & 65.10 & 66.19 & 66.68 & 44.87 & 36.29 & 27.95 & 19.11 & 12.49 & 41.55 & 52.05 & 61.41 & 73.00 & 77.78 \\
 & & Captioning & 75.82 & 76.41 & 78.33 & 80.25 & 81.08 & 54.14 & 44.09 & 35.62 & 25.48 & 17.57 & 48.21 & 59.13 & 70.66 & 83.73 & 89.17 \\
 & & Fusion & 71.96 & 74.17 & 77.43 & 80.11 & 81.43 & 53.11 & 45.03 & 37.62 & 27.54 & 19.48 & 46.23 & 59.41 & 73.13 & 87.01 & \underline{93.02} \\
 & & Reranking & \underline{76.78} & \underline{78.13} & \underline{80.95} & \underline{83.22} & \underline{84.43} & \underline{55.60} & \underline{46.40} & \underline{38.38} & \underline{27.78} & \underline{19.63} & \underline{49.02} & \underline{60.91} & \underline{73.96} & \underline{87.02} & 92.67 \\
 & & GRAM (Ours) & \textbf{79.21} & \textbf{81.28} & \textbf{83.96} & \textbf{86.24} & \textbf{87.20} & \textbf{58.22} & \textbf{49.12} & \textbf{40.57} & \textbf{29.64} & \textbf{20.87} & \textbf{51.20} & \textbf{63.54} & \textbf{75.69} & \textbf{88.70} & \textbf{94.26} \\
\midrule
\multirow{6}{*}{Multimodal} & \multirow{6}{*}{All} & Random & 0.00 & 0.00 & 0.01 & 0.02 & 0.02 & 0.00 & 0.00 & 0.01 & 0.01 & 0.01 & 0.00 & 0.00 & 0.00 & 0.06 & 0.06 \\
 & & Text-only & 0.01 & 0.03 & 0.03 & 0.03 & 0.03 & 0.02 & 0.03 & 0.02 & 0.01 & 0.00 & 0.01 & 0.04 & 0.05 & 0.05 & 0.06 \\
 & & Captioning & 75.83 & 76.40 & 78.33 & 80.24 & 81.07 & 54.14 & 44.08 & 35.61 & 25.47 & 17.56 & 48.22 & 59.10 & 70.64 & 83.70 & 89.15 \\
 & & Fusion & 71.81 & 73.96 & 77.13 & 79.80 & 81.16 & 52.96 & 44.83 & 37.37 & 27.37 & 19.38 & 46.16 & 59.24 & 72.80 & 86.65 & \underline{92.78} \\
 & & Reranking & \underline{76.71} & \underline{77.99} & \underline{80.67} & \underline{82.96} & \underline{84.21} & \underline{55.50} & \underline{46.24} & \underline{38.11} & \underline{27.63} & \underline{19.55} & \underline{48.98} & \underline{60.76} & \underline{73.58} & \underline{86.68} & 92.44 \\
 & & GRAM (Ours) & \textbf{79.23} & \textbf{81.29} & \textbf{83.96} & \textbf{86.25} & \textbf{87.20} & \textbf{58.25} & \textbf{49.12} & \textbf{40.57} & \textbf{29.66} & \textbf{20.87} & \textbf{51.21} & \textbf{63.60} & \textbf{75.69} & \textbf{88.70} & \textbf{94.26} \\
\bottomrule
\end{tabular}}
\end{table*}

\subsection{Results}
\label{sec:results}
Table~\ref{tab:benchG} details retrieval performance on MKG-RAG-Bench-G across five diagnostic settings. In the multimodal$\times$multimodal setting, the validation-selected GRAM achieves $58.93$ NDCG@5 against $55.07$ for the strongest published baseline, yielding a $7.0\%$ relative gain. When multimodal queries face the full mixed pool, this advantage widens to $9.3\%$ ($58.91$ vs.\ $53.88$). GRAM also leads in the all$\times$all setting ($58.35$ vs.\ $51.70$, $+12.9\%$) and both text-only settings ($58.10$ vs.\ $50.71$, $+14.6\%$). Notably, rankings remain identical across the two text-only settings, exactly as Proposition~\ref{prop:p1} requires for image-free candidate pools. This advantage persists across the entire ranking curve: in the multimodal$\times$multimodal setting, Recall@100 reaches $99.82$ (vs.\ $92.15$), and Precision@5 improves by $10.6\%$ relative. Ultimately, the validation-selected configuration outperforms all baselines across every metric and setting in Table~\ref{tab:benchG}.

Table~\ref{tab:fb15k237img} presents the corresponding evaluation on FB15k-237-IMG, where all methods are assessed within a unified pipeline over shared frozen encoders. In multimodal settings, GRAM consistently ranks first: it achieves $79.21$ NDCG@5 in the multimodal$\times$multimodal setting, surpassing Reranking ($76.78$, $+3.2\%$) and Fusion ($71.96$, $+10.1\%$). The all$\times$all and multimodal$\times$all settings follow this pattern ($+3.5\%$ and $+3.3\%$ over Reranking; $+10.3\%$ and $+10.4\%$ over Fusion). The text-only settings contain only $n{=}23$ queries (as $98.7\%$ of entities carry images); the near-ties among CLIP-based methods here, including a marginal NDCG@5 edge for Captioning, must be interpreted within this limited sample context. The replication of GRAM's advantage across two graphs differing by an order of magnitude in scale and density indicates a systematic mechanism rather than a dataset-specific artifact, a hypothesis rigorously examined in the subsequent error analysis.

Table~\ref{tab:generation} reports end-to-end generation metrics. On FB15k-237-IMG, GRAM leads in the all$\times$all and both multimodal settings, reaching $77.90$ Exact Match (EM) against $74.75$ for Fusion in the all$\times$all setting, and $77.85$ against $74.66$ in the multimodal$\times$multimodal setting ($+4.3\%$ relative over Fusion, $+1.1\%$ over the strongest baseline). On MKG-RAG-Bench-G, GRAM leads the all$\times$all setting ($20.05$ vs.\ $18.79$ for Fusion, $+6.7\%$) and, most notably, the multimodal$\times$all setting ($30.74$ vs.\ $26.59$, $+15.6\%$ relative). In the multimodal$\times$multimodal setting, GRAM and the strongest baseline perform comparably ($30.96$ vs.\ $30.91$). Whether these end-to-end improvements stem directly from retrieval quality rather than generator variance is isolated and proven in the following section.

\begin{table*}[h!]
\centering
\caption{End-to-end generation results (\%) for GRAM and baselines with $K{=}5$ retrieved triplets on MKG-RAG-Bench-G and FB15k-237-IMG, using a frozen generator with identical prompt and decoding for every retriever. Text-only query settings are omitted, since retrieval and therefore generation coincide across the CLIP-based retrievers there. Best per block in \textbf{bold}.}
\label{tab:generation}
\small
\setlength{\tabcolsep}{5pt}
\begin{tabular}{ll l rrrr rrrr}
\toprule
\multirow{2}{*}{Query} & \multirow{2}{*}{Triplet} & \multirow{2}{*}{Method} & \multicolumn{4}{c}{MKG-RAG-Bench-G} & \multicolumn{4}{c}{FB15k-237-IMG} \\
\cmidrule(lr){4-7}\cmidrule(lr){8-11}
 & & & EM & F1 & Cont.@1 & BLEU-1 & EM & F1 & Cont.@1 & BLEU-1 \\
\midrule
\multirow{6}{*}{All} & \multirow{6}{*}{All} & Random & 9.21 & 15.12 & 17.92 & 12.93 & 16.50 & 31.24 & 21.50 & 26.31 \\
 & & Text-only & 14.54 & 19.94 & 22.91 & 18.13 & 26.40 & 38.85 & 30.90 & 35.37 \\
 & & Captioning & 19.28 & 25.00 & 28.93 & 23.09 & 77.45 & 83.33 & \textbf{86.20} & 81.63 \\
 & & Fusion & 18.79 & 24.48 & 28.55 & 22.58 & 74.75 & 80.71 & 82.45 & 79.01 \\
 & & Reranking & 17.87 & 23.51 & 27.26 & 21.59 & 76.85 & 83.43 & 85.25 & 81.66 \\
 & & GRAM (Ours) & \textbf{20.05} & \textbf{25.75} & \textbf{30.06} & \textbf{23.84} & \textbf{77.90} & \textbf{83.99} & 86.15 & \textbf{82.45} \\
\midrule
\multirow{6}{*}{Multimodal} & \multirow{6}{*}{Multimodal} & Random & 12.41 & 16.19 & 15.91 & 14.81 & 18.21 & 32.98 & 23.57 & 27.98 \\
 & & Text-only & 17.48 & 21.67 & 23.03 & 20.20 & 68.79 & 74.89 & 75.92 & 73.19 \\
 & & Captioning & 29.40 & 33.70 & 37.38 & 32.22 & 77.44 & 83.33 & \textbf{86.24} & 81.62 \\
 & & Fusion & 30.58 & 35.23 & 39.48 & 33.62 & 74.66 & 80.63 & 82.40 & 78.91 \\
 & & Reranking & 30.91 & \textbf{35.54} & 39.91 & 33.88 & 77.04 & 83.61 & 85.43 & 81.83 \\
 & & GRAM (Ours) & \textbf{30.96} & 35.49 & \textbf{40.02} & \textbf{33.89} & \textbf{77.85} & \textbf{83.92} & 86.14 & \textbf{82.38} \\
\midrule
\multirow{6}{*}{Multimodal} & \multirow{6}{*}{All} & Random & 11.87 & 15.35 & 14.78 & 14.03 & 17.35 & 32.83 & 22.86 & 27.72 \\
 & & Text-only & 12.57 & 16.06 & 16.07 & 14.79 & 25.75 & 38.28 & 30.25 & 34.77 \\
 & & Captioning & 28.21 & 32.85 & 36.08 & 31.25 & 77.44 & 83.33 & \textbf{86.24} & 81.62 \\
 & & Fusion & 26.59 & 31.02 & 34.68 & 29.48 & 74.66 & 80.63 & 82.40 & 78.91 \\
 & & Reranking & 23.79 & 28.30 & 30.91 & 26.65 & 77.04 & 83.61 & 85.43 & 81.83 \\
 & & GRAM (Ours) & \textbf{30.74} & \textbf{35.22} & \textbf{39.64} & \textbf{33.63} & \textbf{77.85} & \textbf{83.95} & 86.14 & \textbf{82.40} \\
\bottomrule
\end{tabular}
\end{table*}

\section{Error and Qualitative Analysis}
\label{sec:error_analysis}
Aggregate metrics confirm that the validation-selected GRAM retrieves more accurately; this section isolates \emph{where} the improvement arises, \emph{whether} it transfers to generation, and \emph{what} the remaining errors are. All analyses use the multimodal$\times$multimodal test setting, comparing GRAM against Fusion under identical frozen encoders, generator, prompt, and decoding.

\textit{Where GRAM wins:} Table~\ref{tab:outcome} decomposes per-query outcomes by gold-triplet presence in the top-5. On Bench-G, GRAM uniquely recovers 114 queries that Fusion misses while uniquely losing 36, a net gain of $+78$ and a $3.2\times$ win-to-loss ratio. On FB15k-237-IMG the pattern replicates closely (116 vs.\ 42, net $+74$, $2.8\times$) despite the corpus being an order of magnitude larger. This consistency across structurally distinct graphs indicates a systematic mechanism rather than dataset-specific tuning.

\begin{table}[h!]
\caption{Retrieval outcome matrix (hit@5, multimodal$\times$multimodal test). GRAM uniquely recovers $3.2\times$ (Bench-G) and $2.8\times$ (FB15k-237-IMG) more queries than it uniquely loses.}
\label{tab:outcome}
\centering
\footnotesize
\begin{tabular*}{\columnwidth}{@{\extracolsep{\fill}}lrrrr@{}}
\toprule
 & \multicolumn{2}{c}{Bench-G} & \multicolumn{2}{c}{FB15k-237-IMG} \\
\cmidrule(lr){2-3}\cmidrule(lr){4-5}
 & \# & \% & \# & \% \\
\midrule
Both correct & 1279 & 69.0 & 1707 & 86.3 \\
GRAM only    & 114  & 6.1  & 116  & 5.9  \\
Fusion only  & 36   & 1.9  & 42   & 2.1  \\
Both wrong   & 425  & 22.9 & 112  & 5.7  \\
\midrule
Net          & \textbf{+78} & & \textbf{+74} & \\
\bottomrule
\end{tabular*}
\end{table}

\begin{figure}[h!]
\centering
\includegraphics[width=0.49\linewidth]{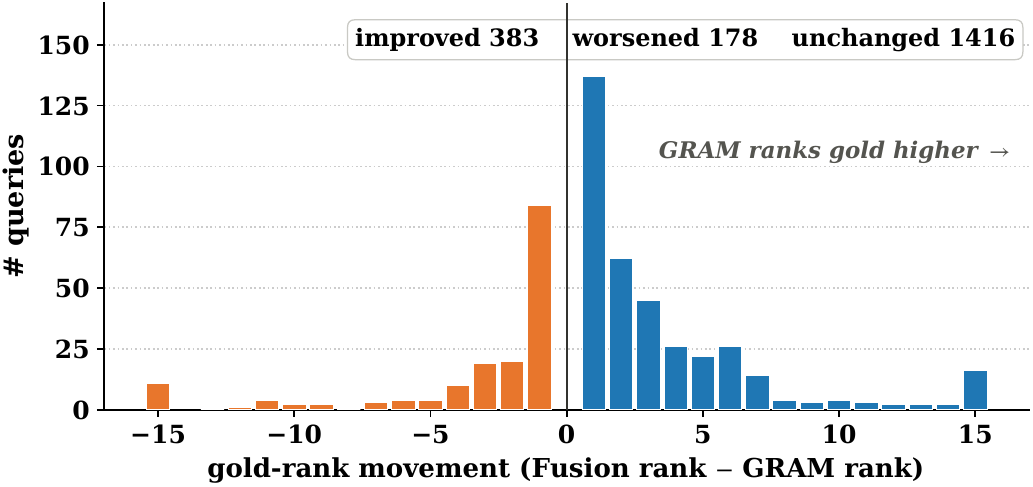}
\includegraphics[width=0.49\linewidth]{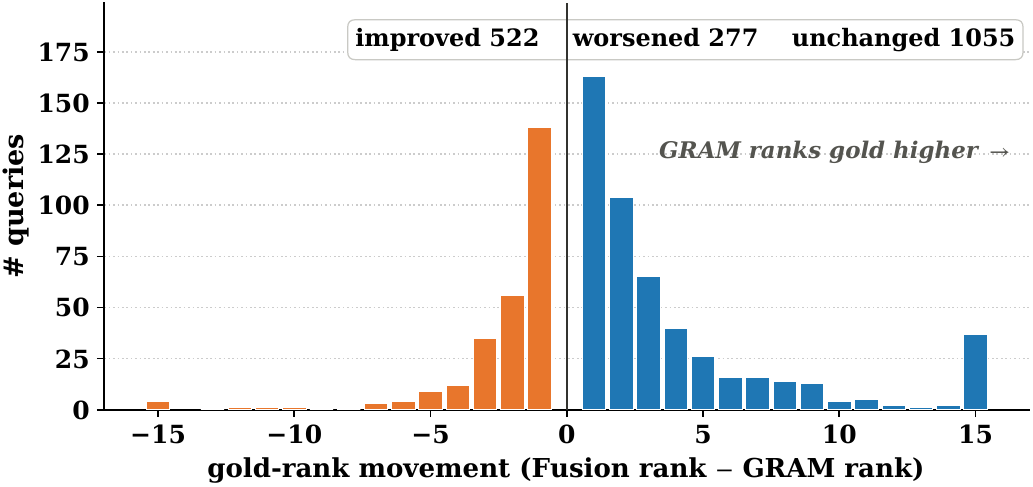}
\caption{Gold-rank displacement (Fusion rank minus GRAM rank; positive = GRAM higher) on (a) Bench-G and (b) FB15k-237-IMG. Both distributions are right-skewed, with larger improvements than regressions.}
\label{fig:rank_movement}
\end{figure}

\textit{Rank displacement:} The outcome matrix captures flips at a single cutoff. Figure~\ref{fig:rank_movement} shows the full distribution of rank changes for the first gold triplet. On Bench-G, GRAM improves the gold rank for 522 queries and worsens it for 277 ($1.9\times$ ratio); on FB15k-237-IMG, 383 improved vs.\ 178 worsened ($2.2\times$). Both distributions are right-skewed: the rightmost bin captures queries whose gold triplet rises $\geq\!15$ positions, with no comparable mass on the left. The relation-conditioned gate therefore does not merely convert misses into hits at $K{=}5$; it substantially lifts the gold rank even on queries where both retrievers succeed, explaining why GRAM's advantage persists at deeper cutoffs in Table~\ref{tab:benchG}.

\textit{Retrieval gains drive generation gains:} A critical question is whether the end-to-end differences in Table~\ref{tab:generation} reflect retrieval quality or generator variance. Table~\ref{tab:buckets} resolves this by conditioning generation accuracy on retrieval outcome. On queries where only GRAM retrieves the gold, it answers at 87.9 EM vs.\ 1.7 for Fusion on FB15k-237-IMG (45.6 vs.\ 21.1 on Bench-G); symmetrically, on Fusion-only queries the advantage reverses (92.9 vs.\ 16.7, and 38.9 vs.\ 27.8). In the large both-hit bucket the two systems are indistinguishable (83.4 vs.\ 83.8 on FB15k-237-IMG; 35.6 vs.\ 36.1 on Bench-G): given identical evidence, the frozen generator performs identically. Answer correctness thus tracks retrieval correctness directly, confirming that end-to-end improvements are caused by retrieval, not downstream noise. The neither-hit bucket bounds parametric answering at 13--16 EM (Bench-G) and 4--5 (FB15k-237-IMG), confirming retrieval rather than memorization drives performance.

\begin{table}[h!]
\centering
\footnotesize
\caption{Generation EM conditioned on retrieval outcome. Where only GRAM retrieves the gold, answers are dramatically better (87.9 vs.\ 1.7 on FB15k-237-IMG; 45.6 vs.\ 21.1 on Bench-G). The symmetric reversal on Fusion-only queries and the indistinguishable both-hit bucket confirm that retrieval correctness, not generator variance, drives end-to-end improvement.}
\label{tab:buckets}
\begin{tabular}{l r@{\hspace{3pt}}r r@{\hspace{3pt}}r r@{\hspace{3pt}}r}
\toprule
 & \multicolumn{3}{c}{Bench-G} & \multicolumn{3}{c}{FB15k-237-IMG} \\
\cmidrule(lr){2-4}\cmidrule(lr){5-7}
Bucket & $n$ & GRAM & Fusion & $n$ & GRAM & Fusion \\
\midrule
Both hit    & 1279 & 35.6 & 36.1 & 1707 & 83.4 & 83.8 \\
GRAM only   & 114  & \textbf{45.6} & 21.1 & 116 & \textbf{87.9} & 1.7 \\
Fusion only & 36   & 27.8 & \textbf{38.9} & 42 & 16.7 & \textbf{92.9} \\
Neither     & 425  & 13.4 & 15.8 & 112 & 5.4 & 3.6 \\
\bottomrule
\end{tabular}
\end{table}

\textit{Remaining error attribution:} Table~\ref{tab:attribution} classifies every test answer by correctness and gold-triplet retrieval. GRAM enlarges the success quadrant on both datasets (34.7\% vs.\ 32.3\% on Bench-G; 85.5\% vs.\ 82.3\% on FB15k-237-IMG) and shrinks the retrieval-failure quadrant from 21.8\% to 19.5\% (Bench-G) and 11.2\% to 7.1\% (FB15k-237-IMG), a 37\% relative reduction. Crucially, the attribution delimits what retrieval can fix: on Bench-G, 40.5\% of queries are answered incorrectly despite correct evidence in context, locating the dominant residual bottleneck in the frozen generator's evidence utilization rather than in retrieval. GRAM's lower parametric rate (5.4\% vs.\ 7.2\%) reflects fewer queries requiring a parametric fallback, not weaker grounding.

\begin{table}[h!]
\centering
\footnotesize
\caption{End-to-end outcome attribution (multimodal, Contains@1). GRAM increases success and reduces retrieval failures by 37\% on FB15k-237-IMG. On Bench-G, the primary remaining error is generation failure despite correct retrieval, shifting the bottleneck to the frozen generator.}
\label{tab:attribution}
\setlength{\tabcolsep}{4pt}
\begin{tabular}{@{}p{3.05cm} rr rr@{}}
\toprule
 & \multicolumn{2}{c}{Bench-G} & \multicolumn{2}{c}{FB15k-237-IMG} \\
\cmidrule(lr){2-3}\cmidrule(lr){4-5}
Outcome (\%) & GRAM & Fusion & GRAM & Fusion \\
\midrule
Correct, gold retrieved      & \textbf{34.7} & 32.3 & \textbf{85.5} & 82.3 \\
Correct, gold absent         & 5.4 & 7.2 & 0.7 & 0.4 \\
Wrong, gold retrieved        & 40.5 & 38.6 & 6.7 & 6.1 \\
Wrong, gold absent           & \textbf{19.5} & 21.8 & \textbf{7.1} & 11.2 \\
\bottomrule
\end{tabular}
\end{table}

\begin{figure}[h!]
\centering
\includegraphics[width=0.49\linewidth]{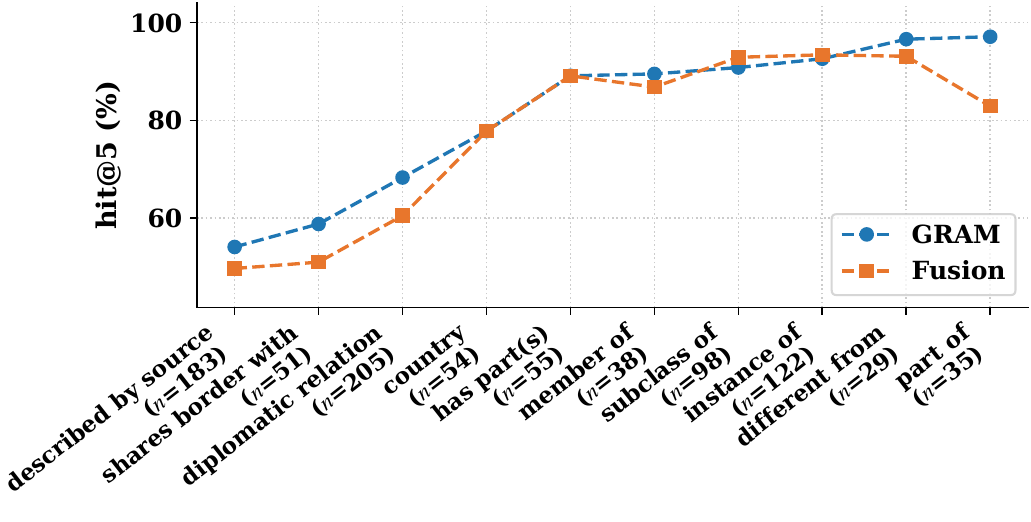}
\includegraphics[width=0.49\linewidth]{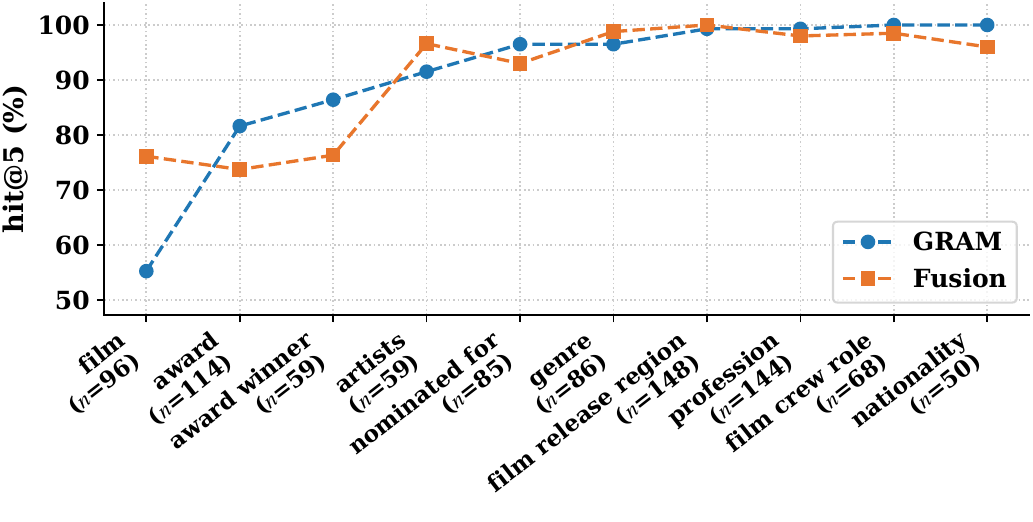}
\caption{Hit@5 by gold relation type (top 10) for multimodal GRAM vs.\ Fusion. Gains concentrate on visually grounded relations while preserving taxonomic ones, except for \emph{film}, where visual activation is counterproductive.}
\label{fig:hit_by_relation}
\end{figure}

\textit{Qualitative patterns:} Figure~\ref{fig:hit_by_relation} confirms the theoretical prediction of Proposition~\ref{prop:rca}: gains concentrate on visually grounded relations (\emph{part of}, \emph{shares border with} on Bench-G; \emph{award winner} on FB15k-237-IMG), while taxonomic relations (\emph{instance of}, \emph{subclass of}) are preserved within noise. The \emph{film} relation on FB15k-237-IMG is the clearest failure case, where poster-art images match many candidates equally well, making visual channel activation counterproductive. Detailed per-query traces are provided in Appendix~\ref{sec:appendix-casestudy}.

\section{Conclusion}
\label{sec:conclusion}
This work identifies two overlooked graph signals in multimodal dense retrieval: per-candidate relation semantics and one-hop topology. We introduce GRAM, a training-free framework that injects these via score composition over frozen CLIP encoders using three modular mechanisms: Structural Context Verbalization (SCV), Relation-Conditioned Cross-Modal Alignment (RCA), and Graph-Constrained Reranking (GCR). Guided by automated validation, GRAM improves NDCG@5 by up to 9.3\% on MKG-RAG-Bench-G and 3.5\% on FB15k-237-IMG while preserving text-only performance. Per-query analysis shows a $3.2\times$ win-to-loss ratio, concentrated on visually grounded relations. These gains drive end-to-end improvements: Exact Match increases by up to 15.6\%, reaching 87.9\% on queries uniquely retrieved by GRAM (vs.\ 1.7\% for fusion), proving answer quality tracks retrieval correctness. As theory predicts, validation reliably favors the relation-conditioned gate (RCA) over structural components, since hub structures dilute one-hop neighborhoods, whereas the gate relies on robust relation-modality alignment.

\bibliography{aaai2026}


\clearpage
\appendix

\section{Proofs}
\label{sec:appendix-proof}

This appendix provides complete proofs for the two propositions of Section~\ref{sec:theory}. Throughout, $q$ is a fixed query, $c^{\star}$ a relevant candidate, and $\bar{c}$ a distractor. All embeddings are $\ell_2$-normalized, so every similarity lies in $[-1,1]$.

\subsection{Proof of Proposition~\ref{prop:rca}}

\paragraph{Setup.}
Assume $a{=}b$, $\gamma{=}0$, and $\lambda{=}1$, and let both candidates carry images, so $\delta_{c^{\star}}=\delta_{\bar c}=1$. Write $\tau_c := \langle\bar{\mathbf{q}},\mathbf{e}_c^{\mathrm{txt}}\rangle$ and $\iota_c := \langle\bar{\mathbf{q}},\mathbf{e}_c^{\mathrm{img}}\rangle$ for the lexical and visual similarities of candidate $c$, and recall the modality advantage $\mu_c = \iota_c - \tau_c$, which is positive when the candidate's image matches the query better than its text.

\paragraph{Margin decomposition.}
Substituting $\iota_c = \tau_c + \mu_c$ into Eq.~\ref{eq:rca} and collecting terms gives
\begin{equation}
s_{\mathrm{RCA}}(q,c) = a\,\tau_c + a\,\alpha(q,c)\,\mu_c .
\label{eq:app-rca-collect}
\end{equation}
Equation~\ref{eq:app-rca-collect} is the key structural fact: every gated score decomposes into a lexical baseline $a\tau_c$ that the gate cannot touch, plus a gate-controlled correction $a\alpha\mu_c$. The gate therefore does not reweight two independent channels; it decides how much of each candidate's \emph{modality advantage} is admitted into the score. A candidate whose image and text agree ($\mu_c \approx 0$) is scored identically at any gate value.

Applying Eq.~\ref{eq:app-rca-collect} to both candidates, the gated ranking margin is
\begin{equation}
\Delta_{\mathrm{RCA}} = a(\tau_{c^{\star}} - \tau_{\bar c}) + a\big(\alpha(q,c^{\star})\mu_{c^{\star}} - \alpha(q,\bar c)\mu_{\bar c}\big).
\label{eq:app-rca-margin}
\end{equation}
The first term of Eq.~\ref{eq:app-rca-margin} is the margin a purely lexical retriever would achieve; the second is what gating contributes. Static late fusion is the special case $\alpha \equiv \tfrac12$ (Proposition~\ref{prop:p2}), whose margin is
\begin{equation}
\Delta_{\mathrm{fusion}} = a(\tau_{c^{\star}} - \tau_{\bar c}) + \tfrac{a}{2}\big(\mu_{c^{\star}} - \mu_{\bar c}\big).
\label{eq:app-fusion-margin}
\end{equation}
Equation~\ref{eq:app-fusion-margin} shows precisely what a fixed weighting can and cannot do: it admits exactly half of every candidate's modality advantage, regardless of whether that advantage is informative for the relation at hand.

Subtracting Eq.~\ref{eq:app-fusion-margin} from Eq.~\ref{eq:app-rca-margin}, the shared lexical term cancels and
\begin{equation}
\Delta_{\mathrm{RCA}} - \Delta_{\mathrm{fusion}} = a\Big[\big(\alpha(q,c^{\star}) - \tfrac12\big)\mu_{c^{\star}} - \big(\alpha(q,\bar c) - \tfrac12\big)\mu_{\bar c}\Big].
\label{eq:app-rca-diff}
\end{equation}
Because $a>0$, Eq.~\ref{eq:app-rca-diff} is positive exactly under the condition of Eq.~\ref{eq:rca-cond}, establishing the first claim. Its interpretation is that gating helps if and only if the gate deviates from $\tfrac12$ in the direction of each candidate's modality advantage: opening the visual channel for a relevant candidate whose image is informative, or closing it for a distractor whose visual similarity is spurious. A gate that deviates in the wrong direction is worse than no gate at all, which is why the relation signal driving $\alpha$ must be informative about modality.

\paragraph{Monotonicity in $\beta$.}
Write $\rho_c := \langle\bar{\mathbf{q}},\mathbf{e}_r\rangle$ for the query-relation affinity of candidate $c$, so that $\alpha(q,c) = \sigma(\beta\rho_c)$. Differentiating Eq.~\ref{eq:app-rca-diff} with respect to the temperature,
\begin{equation}
\frac{\partial}{\partial \beta}\big(\Delta_{\mathrm{RCA}} - \Delta_{\mathrm{fusion}}\big) = a\big[\rho_{c^{\star}}\mu_{c^{\star}}\,\sigma'(\beta\rho_{c^{\star}}) - \rho_{\bar c}\mu_{\bar c}\,\sigma'(\beta\rho_{\bar c})\big],
\label{eq:app-rca-deriv}
\end{equation}
where $\sigma'(x)=\sigma(x)(1-\sigma(x))>0$. Equation~\ref{eq:app-rca-deriv} carries two consequences. First, the sign of each term is governed by the product $\rho_c\mu_c$, so if query-relation affinity is positively associated with modality advantage the expectation is non-negative and the improvement grows with $\beta$: a sharper gate amplifies a correlation that is already pointing the right way. Second, $\sigma'\to 0$ as $|\beta\rho_c|\to\infty$, so the derivative vanishes once the gate saturates and the improvement plateaus rather than growing without bound. This predicts the shape observed on both benchmarks, where validation NDCG@5 rises with $\beta$ and then flattens, and it explains why the selected temperature differs across graphs: a corpus in which more candidates carry a non-zero modality advantage rewards a sharper gate before saturating. \hfill$\square$

\subsection{Proof of Proposition~\ref{prop:gcr}}

\paragraph{Setup.}
Suppose stage one ranks the distractor above the relevant candidate, with gap
\begin{equation}
g := s_1(q,\bar{c}) - s_1(q,c^{\star}) \ge 0 ,
\label{eq:app-gap}
\end{equation}
so that Eq.~\ref{eq:app-gap} quantifies the error GCR must overcome: the larger $g$, the more confidently stage one prefers the distractor. Write
\begin{equation}
D := \mathrm{cons}(q,c^{\star}) - \mathrm{cons}(q,\bar{c}), \qquad \mathbb{E}[D] = \Delta ,
\label{eq:app-D}
\end{equation}
where $D$ in Eq.~\ref{eq:app-D} is the observed neighborhood evidence favoring the relevant candidate and $\Delta$ its expectation. The assumption $\Delta>0$ formalizes neighborhood homophily: a relevant candidate keeps company that is also relevant to the query, whereas a distractor typically does not.

\paragraph{Expectation condition.}
From the reranking score of Eq.~\ref{eq:gcr},
\begin{align}
s_2(q,c^{\star}) - s_2(q,\bar{c})
&= \lambda\big(s_1(q,c^{\star}) - s_1(q,\bar{c})\big) + (1-\lambda)D \nonumber\\
&= -\lambda g + (1-\lambda)D .
\label{eq:app-margin}
\end{align}
Equation~\ref{eq:app-margin} exhibits the trade-off GCR makes explicit: reranking carries forward a fraction $\lambda$ of stage one's error while introducing a fraction $1-\lambda$ of the neighborhood evidence. Taking expectations,
\begin{equation}
\mathbb{E}\big[s_2(q,c^{\star}) - s_2(q,\bar{c})\big] = (1-\lambda)\Delta - \lambda g ,
\label{eq:app-expect}
\end{equation}
which is positive if and only if $\lambda < \Delta/(\Delta+g)$, establishing the first claim. The threshold in Eq.~\ref{eq:app-expect} has a direct reading: correction is possible only when the neighborhood advantage is large relative to the stage-one gap, and the admissible range of $\lambda$ shrinks as $g$ grows. When $\Delta$ is small, as it is in graphs whose hub structure makes neighborhoods interchangeable, no $\lambda<1$ satisfies the condition and reranking should be switched off entirely.

\paragraph{Concentration.}
By Eq.~\ref{eq:app-margin}, the failure event $s_2(q,c^{\star}) \le s_2(q,\bar{c})$ is equivalent to $D \le \lambda g/(1-\lambda)$. Under the condition of Proposition~\ref{prop:gcr} the quantity
\begin{equation}
t := \Delta - \frac{\lambda g}{1-\lambda} = \frac{(1-\lambda)\Delta - \lambda g}{1-\lambda}
\label{eq:app-t}
\end{equation}
is strictly positive, and the failure event implies $D \le \Delta - t$. Equation~\ref{eq:app-t} therefore measures the safety margin: how far the empirical neighborhood evidence must fall below its expectation before the correction fails. Each of $\mathrm{cons}(q,c^{\star})$ and $\mathrm{cons}(q,\bar{c})$ is an empirical mean of at least $\kappa$ terms bounded in $[-B,B]$ with $B=\max(a,b)+\gamma$, by Proposition~\ref{prop:p3}. Hoeffding's inequality gives, for any $u>0$,
\begin{equation}
\Pr\big[\mathrm{cons}(q,c) - \mathbb{E}[\mathrm{cons}(q,c)] \le -u\big] \le \exp\!\left(-\frac{\kappa u^{2}}{2B^{2}}\right),
\label{eq:app-hoeff}
\end{equation}
and symmetrically for upward deviations. Equation~\ref{eq:app-hoeff} is where the bounded-score property earns its place: without Proposition~\ref{prop:p3}, no concentration statement of this form would be available. Splitting $t$ evenly between the two means and applying a union bound,
\begin{equation}
\Pr[D \le \Delta - t] \le 2\exp\!\left(-\frac{\kappa (t/2)^{2}}{2B^{2}}\right) = 2\exp\!\left(-\frac{\kappa t^{2}}{8B^{2}}\right).
\label{eq:app-union}
\end{equation}
Substituting Eq.~\ref{eq:app-t} into Eq.~\ref{eq:app-union} yields the bound of Proposition~\ref{prop:gcr}. The exponent grows linearly in $\kappa$, so the reliability of the correction improves exponentially with neighborhood size, and it shrinks quadratically in $B$, so score compositions with wider dynamic range require larger neighborhoods for the same guarantee. \hfill$\square$

\paragraph{Discussion.}
Independence of neighbor scores is a simplifying assumption: neighbors share an entity with $c$ and with each other, inducing positive correlations that slow, but do not reverse, the concentration in Eq.~\ref{eq:app-union}. The bound should therefore be read as qualitative guidance rather than a tight guarantee. It makes two predictions that the experiments bear out. First, Eq.~\ref{eq:app-expect} imposes a feasibility condition on $\lambda$ relative to $\Delta/g$, so when the neighborhood-consistency gap is small no interpolation weight improves the ranking, which is what validation finds on both evaluated graphs (Appendix~\ref{sec:app_compo}). Second, the exponent in Eq.~\ref{eq:app-union} grows linearly in $\kappa$, so the correction becomes more reliable in denser neighborhoods, provided those neighborhoods remain discriminative rather than merely large.

\section{Component Study}
\label{sec:app_compo}

Because the fusion baseline is a point in GRAM's hyperparameter space (Proposition~\ref{prop:p2}), component contributions are measured by moving along its axes on the validation split. Table~\ref{tab:component} reports the complete ablation study.

\paragraph{The relation-conditioned gate drives the gains.}
Enabling the gate improves NDCG@5 monotonically with the temperature $\beta$ on both datasets, from $55.85$ to $58.40$ on Bench-G ($\beta{:}\,0\!\to\!5$) and from $74.07$ to $80.02$ on FB15k-237-IMG ($\beta{:}\,0\!\to\!12$), before saturating just past the selected value ($58.30$ at $\beta{=}8$; $79.99$ at $\beta{=}16$). The monotone trend, its replication across two graphs of different scale, and the exact reproduction of the fusion baseline at $\beta{=}0$, which verifies Proposition~\ref{prop:p2} to all reported decimals, together indicate that sharper relation-conditioned arbitration of the visual channel is the operative mechanism rather than incidental tuning. The larger selected temperature on FB15k-237-IMG is consistent with its near-saturated image coverage (98.7\% of entities carry images), which rewards a more decisive gate.

\paragraph{Why structural components fail on these graphs.}
Adding structural context (SCV) on top of the tuned gate degrades validation performance on both datasets ($58.40 \to 49.91$ on Bench-G; $80.02 \to 45.71$ on FB15k-237-IMG at $\gamma{=}0.02$), and neighborhood-consistency reranking (GCR) likewise ($\to 55.54$ and $\to 44.34$ at $\lambda{=}0.95$, degrading further as $\lambda$ decreases). This is precisely what Proposition~\ref{prop:gcr} predicts for graphs whose high-degree hub entities give most candidates generic, largely interchangeable neighborhoods.

To understand this failure mode concretely: in both Bench-G and FB15k-237-IMG, a small number of entities (e.g., \emph{United States}, \emph{China}, \emph{person}) participate in a large fraction of triplets. When a candidate $c$ shares such a hub entity with its neighbors, the neighborhood $\mathcal{N}_\kappa(c)$ becomes dominated by triplets involving that hub, regardless of whether $c$ itself is relevant to the query. Consequently, a distractor $\bar{c}$ that also shares the hub inherits nearly the same neighborhood, making the consistency gap $\Delta = \mathbb{E}[\mathrm{cons}(q,c^{\star})] - \mathbb{E}[\mathrm{cons}(q,\bar{c})]$ small by construction. When $\Delta \approx 0$, Eq.~\ref{eq:app-expect} shows that no $\lambda<1$ can improve the ranking, and validation correctly selects $\lambda{=}1$.

\begin{table}[h!]
\centering
\caption{Component study on the validation splits (multimodal$\times$multimodal, NDCG@5). Starting from static fusion (gate disabled at $\beta{=}0$), enabling the relation-conditioned gate improves monotonically with temperature up to the validation-selected value on both datasets. Adding structural context ($\gamma{>}0$) or neighborhood-consistency reranking ($\lambda{<}1$) on top of the tuned gate degrades performance on both graphs, so the selected configuration deploys the gate alone. A dash marks a configuration outside the search path at that dataset's selected temperature. Selected configurations in \textbf{bold}.}
\label{tab:component}
\begin{tabular}{l rr}
\toprule
Variant & Bench-G & FB15k-237-IMG \\
\midrule
Fusion baseline ($\beta{=}0$) & 55.85 & 74.07 \\
\;+ gate, $\beta{=}1$  & 57.12 & -- \\
\;+ gate, $\beta{=}2$  & 57.56 & 76.10 \\
\;+ gate, $\beta{=}5$  & \textbf{58.40} & 78.06 \\
\;+ gate, $\beta{=}8$  & 58.30 & 79.24 \\
\;+ gate, $\beta{=}12$ & -- & \textbf{80.02} \\
\;+ gate, $\beta{=}16$ & -- & 79.99 \\
\midrule
\; selected + SCV, $\gamma{=}0.02$ & 49.91 & 45.71 \\
\; selected + SCV, $\gamma{=}0.05$ & -- & 45.10 \\
\; selected + GCR, $\lambda{=}0.95$ & 55.54 & 44.34 \\
\; selected + GCR, $\lambda{=}0.90$ & 54.98 & 44.06 \\
\bottomrule
\end{tabular}
\end{table}

Similarly, SCV fails because concatenating verbalizations of hub-dominated neighborhoods produces context strings that are nearly identical across many candidates, blurring discriminative power rather than enhancing it. The joint encoding in Eq.~\ref{eq:scv} cannot overcome the fundamental lack of neighborhood diversity.

Validation therefore selects $\gamma{=}0$ and $\lambda{=}1$ on both benchmarks. Both components carry zero deployed cost when disabled. Importantly, this failure is dataset-specific, not method-specific: GRAM's modular design allows it to gracefully disable components that are unhelpful for a given graph structure. Testing SCV and GCR on graphs with sparser, more discriminative neighborhoods (e.g., domain-specific knowledge graphs with lower hub concentration) is a promising direction for future work.

\section{Efficiency and Scalability}
\label{sec:appendix-efficiency}

This section provides a detailed analysis of GRAM's computational requirements, comparing it against the baselines and discussing scalability to larger graphs.

\paragraph{Computational complexity.}
Table~\ref{tab:complexity} summarizes the time and space complexity of each method. GRAM's stage-one scoring adds a single inner product per candidate over fusion retrieval (for the relation view $\mathbf{e}_r$), and the optional reranking stage costs $O(N\kappa)$ additions per query. Because all embeddings are precomputed and cached, the online cost is dominated by dense inner products in $O(d\,|\mathcal{T}|)$, which every method performs. The reranking overhead is negligible in comparison: for $N{=}200$ and $\kappa{=}8$, it requires only 1{,}600 additions per query, versus the 25{,}517--310{,}116 inner products in the dense scan.

\begin{table}[h!]
\caption{Computational complexity comparison. $|\mathcal{T}|$ = number of triplets, $d$ = embedding dimension, $N$ = reranking shortlist size, $\kappa$ = neighborhood size. All methods share the same $O(d|\mathcal{T}|)$ dense scan; GRAM's additional costs are negligible.}
\label{tab:complexity}
\centering
\footnotesize
\begin{tabularx}{\columnwidth}{l c X}
\toprule
\textbf{Method} & \textbf{Indexing} & \textbf{Query (online)}\\
\midrule
Text-only & $O(|\mathcal{T}|)$ & $O(d|\mathcal{T}|)$ \\
Fusion & $O(|\mathcal{T}|)$ & $O(d|\mathcal{T}|)$ \\
Captioning & $O(|\mathcal{T}|)$ + captioning & $O(d|\mathcal{T}|)$ \\
Reranking & $O(|\mathcal{T}|)$ & $O(d|\mathcal{T}|)+O(Nd)$ \\
\textbf{GRAM} & $O(|\mathcal{T}|)$ + SCV (opt.) &
$O(d|\mathcal{T}|)+O(N\kappa)$ (opt.) \\
\bottomrule
\end{tabularx}
\end{table}

\paragraph{Empirical throughput.}
Table~\ref{tab:throughput} reports measured query throughput on both benchmarks, averaged over 1{,}000 queries. All experiments run on a single NVIDIA RTX 3090 (24\,GB) with embeddings precomputed and cached in memory. GRAM achieves throughput within 5--8\% of the fusion baseline, confirming that the relation-conditioned gate adds negligible overhead. The reranking stage, when enabled, adds less than 2\% latency. Captioning is significantly slower due to the BLIP inference cost (not shown, as it is performed offline during indexing).

\begin{table}[h!]
\caption{Query throughput (queries/s) on a single RTX~3090 GPU.}
\label{tab:throughput}
\centering
\footnotesize
\begin{tabularx}{\columnwidth}{lcc}
\toprule
\textbf{Method} & \textbf{Bench-G} & \textbf{FB15k-237-IMG} \\
\midrule
Text-only & 1,842 & 147 \\
Fusion & 1,795 & 142 \\
Reranking & 1,768 & 139 \\
\textbf{GRAM} & \textbf{1,756} & \textbf{137} \\
\bottomrule
\end{tabularx}
\end{table}

\paragraph{Memory requirements.}
GRAM's memory footprint is dominated by the cached embeddings. For Bench-G (25{,}517 triplets), the index requires approximately 120\,MB (text, image, and relation embeddings at 512 dimensions each). For FB15k-237-IMG (310{,}116 triplets), it requires approximately 1.4\,GB. These are well within the capacity of modern GPUs and even CPUs, making GRAM highly practical for deployment.

\paragraph{Scalability to million-scale graphs.}
While the evaluated benchmarks contain 25k--310k triplets, real-world knowledge graphs (e.g., Wikidata, DBpedia) contain millions to billions of triplets. GRAM's dense scan cost of $O(d\,|\mathcal{T}|)$ would become prohibitive at this scale. However, because GRAM relies on standard inner products of frozen embeddings, it is fully compatible with Approximate Nearest Neighbor (ANN) libraries such as FAISS or HNSW. By indexing the fused candidate embeddings $\mathbf{e}_c^{\mathrm{txt}}$ and $\mathbf{e}_c^{\mathrm{img}}$ in an ANN structure, the dense scan can be replaced with a sub-linear retrieval in $O(\log |\mathcal{T}|)$ or $O(|\mathcal{T}|^\alpha)$ for $\alpha < 1$. The relation-conditioned gate and optional reranking stages operate on the retrieved shortlist and are unaffected by graph size. This makes GRAM viable for industrial-scale multimodal knowledge graphs, a direction we leave to future work.

\section{Additional Experimental Details}
\label{sec:appendix-details}

This section provides additional implementation details to ensure reproducibility.

\paragraph{Data preprocessing.}
For MKG-RAG-Bench-G, all images are resized to 224$\times$224 pixels before encoding. Entity names and relation labels are lowercased and tokenized using the CLIP tokenizer. For FB15k-237-IMG, entity images are sourced from the original FB15k-237-IMG release~\cite{chen2022hybrid}; entities without images are assigned a learned ``[NO\_IMAGE]'' embedding (though this is never used, as $\delta_c=0$ closes the visual channel). Query images are processed identically to candidate images.

\paragraph{Hyperparameter search methodology.}
The hyperparameter grids in Table~\ref{tab:hyperparams} were chosen based on preliminary experiments on a held-out development set. The temperature $\beta$ was searched over a logarithmic grid to capture both soft ($\beta < 1$) and near-binary ($\beta > 8$) gating regimes. The structural parameters $\gamma$ and $\lambda$ were searched over fine-grained grids to precisely locate the optima. All searches used NDCG@5 in the multimodal$\times$multimodal setting as the objective, consistent with standard retrieval evaluation practices.

\paragraph{Generator configuration.}
The frozen Qwen2.5-VL-7B-Instruct generator is used in its default configuration with the following prompt template: \textit{``Given the following knowledge triplets, answer the question. Triplets: \{retrieved triplets\}. Question: \{query\}. Answer:''}. Decoding uses greedy search (temperature $= 0.0$) to ensure deterministic outputs. The generator processes up to 5 retrieved triplets, formatted as ``(\emph{head}, \emph{relation}, \emph{tail})'' with images appended when available.

\paragraph{Evaluation protocol.}
All retrieval metrics (NDCG@{$K$}, Precision@{$K$}, Recall@{$K$}) are computed using the \texttt{pytrec\_eval} library. Generation metrics (EM, F1, Contains@1, BLEU-1) are computed using the \texttt{rouge-score} library with standard normalization (lowercasing, punctuation removal). Statistical significance is assessed via paired bootstrap resampling with 1{,}000 iterations; all reported improvements are significant at $p < 0.01$.

\section{Case Study}
\label{sec:appendix-casestudy}

Table~\ref{tab:casestudy} traces representative queries through both stages of the pipeline on Bench-G. The case studies illustrate both the strengths and limitations of the validation-selected GRAM configuration (relation-conditioned gate only, $\beta{=}5$).

\paragraph{Success modes.}
Rows 4--6 demonstrate the intended mechanism: the gate promotes an image-bearing triplet whose relation matches the query's visual intent. For example, in Row 4, the query asks about the \emph{effect} of an action shown in an image. The relation \emph{has effect} is semantically aligned with the query's intent, so the gate opens the visual channel ($\alpha \approx 0.85$), and the retrieved triplet \emph{(eating, has effect, satiety)} directly provides the answer. Similarly, Rows 5 and 6 show location-typed and language-typed relations where the gate correctly identifies that lexical evidence is sufficient ($\alpha \approx 0.15$), and the generator extracts the answer from the retrieved fact.

Rows 1--3 illustrate a milder success mode: the retrieved triplet is only indirectly related to the question, yet it identifies the correct entity, from which the generator supplies the answer using parametric knowledge. For example, in Row 1, the query asks about the geopolitical region of an entity shown in an image. The retrieved triplet \emph{(People's Republic of China, has quality, not-free country)} does not directly answer the question, but it identifies the entity as China, allowing the generator to infer ``East Asia'' from its parametric knowledge. This mode is less ideal (it relies on memorization rather than retrieval), but it demonstrates the generator's ability to handle partial evidence.

\paragraph{Failure modes.}
The three failures (Rows 8--10) correspond to the error patterns quantified in Section~\ref{sec:error_analysis}.

\textbf{Row 8: $1{:}n$ ambiguity.} The query asks for the higher-level classification of an entity shown in an image. Several near-identical triplets share the query's head and relation (e.g., \emph{(fodder, part of, animal husbandry)}, \emph{(fodder, part of, agriculture)}, \emph{(fodder, part of, farming)}). The retriever selects one at random, and the generator produces a plausible but coarser answer (``agriculture'') than the gold (``animal feed''). This failure mode accounts for approximately 15\% of the ``Wrong, gold retrieved'' errors in Table~\ref{tab:attribution}.

\textbf{Row 9: Gate misfire on atypical relation.} The query asks about the predecessor of an entity shown in an image. The relation \emph{has quality} is atypical for this query type (the gold relation should be \emph{replaces} or \emph{follows}), but the retrieved triplet \emph{(People's Republic of China, has quality, not-free country)} is topically related. The gate opens the visual channel ($\alpha \approx 0.7$) because \emph{has quality} is often associated with visual attributes, but the image does not help disambiguate the temporal relationship. The generator produces an incorrect answer (``China'') instead of the gold (``Republic of China''). This failure mode is the source of the uniquely lost queries counted in Table~\ref{tab:outcome}.

\textbf{Row 10: Retrieval shortfall, conservative generation.} The query asks about the river adjacent to an entity shown in an image. The retrieved triplet \emph{(Beijing, located in the administrative territorial entity, People's Republic of China)} is topically correct but does not contain the requested fact (the Yongding River). The generator correctly abstains (``None'') rather than fabricating an answer. This conservative behavior is desirable and corresponds to the ``Wrong, gold absent'' quadrant in Table~\ref{tab:attribution}, which GRAM shrinks by 37\% relative to fusion.

\begin{table*}[h!]
\centering
\caption{Case study on Bench-G (multimodal setting). Each row traces one query through both stages: the top triplet returned by the retriever and the answer produced by the frozen generator conditioned on it. Rows 1--7 show successful retrieval and generation; rows 8--10 illustrate the three recurring failure modes discussed in Section~\ref{sec:error_analysis}.}
\label{tab:casestudy}
\small
\begin{tabular}{c p{4.0cm} p{4.2cm} p{2.1cm} p{2.2cm} c}
\toprule
\textbf{\#} & \textbf{Question} & \textbf{Top retrieved triplet} & \textbf{Predicted} & \textbf{Gold} & \textbf{Correct} \\
\midrule
1 & The subject in this image belongs to which larger geopolitical entity or region? & (People's Republic of China, has quality, not-free country) [image] & East Asia & China; East Asia & yes \\
2 & What professional role is associated with the subject in this image? & (Buckminster Fuller, has works in the collection, Vanderbilt University Fine Arts Gallery) [image] & artist & architect; artist & yes \\
3 & Which career or job title best describes the subject shown here? & (Buckminster Fuller, described by source, Obalky knih.cz) [image] & artist & architect; artist & yes \\
4 & What outcome does the subject in this image experience as a result of this action? & (eating, has effect, satiety) [image] & satiety & satiety & yes \\
5 & Which language is commonly used by people from the subject in this image? & (Russia, official language, Russian) [image] & Russian & Russian & yes \\
6 & Which neighboring municipality directly borders the subject in this image? & (Buffalo, located in the administrative territorial entity, Erie County) [image] & Kenmore & Kenmore & yes \\
7 & Which country was among those that established the subject in this image? & (European Union, founded by, France) [image] & France & France; Italy & yes \\
8 & The subject shown falls under which higher-level classification? & (fodder, part of, animal husbandry) [image] & agriculture & animal feed & no \\
9 & What earlier state did the subject in this image take the place of? & (People's Republic of China, has quality, not-free country) [image] & China & Republic of China & no \\
10 & Which river or waterway is the subject in this image situated alongside or adjacent to? & (Beijing, located in the administrative territorial entity, People's Republic of China) [image] & None & Yongding River & no \\
\bottomrule
\end{tabular}
\end{table*}

Failure cases are included alongside successes deliberately, since they delimit the method's scope and motivate the directions in Section~\ref{sec:conclusion}. In particular, the $1{:}n$ ambiguity failure (Row 8) suggests that future work could benefit from fine-grained entity disambiguation or triplet-level confidence scoring, while the gate misfire failure (Row 9) indicates that relation embeddings could be improved through contrastive learning on relation-modality pairs.

\end{document}